\documentclass[10pt,twocolumn,letterpaper]{article}
\usepackage[T1]{fontenc}
\usepackage{lmodern}
\usepackage[margin=0.75in,columnsep=0.25in]{geometry}
\usepackage{amsmath,amssymb}
\usepackage[round,authoryear]{natbib}
\usepackage{microtype}
\usepackage{url}
\usepackage{multirow}
\usepackage{graphicx}
\usepackage{wrapfig}
\usepackage{booktabs}
\usepackage{colortbl}
\usepackage{pifont}
\usepackage{xcolor}
\usepackage{listings}
\usepackage{array}
\usepackage{tabularx}
\usepackage{calc}
\usepackage[hidelinks]{hyperref}
\definecolor{promptbox_color}{HTML}{9DC8C8}
\definecolor{table_heat_red}{HTML}{D95B47}

\newcommand{\pdftextlabel}[1]{\hspace*{\widthof{#1}}}
\newcommand{\pdfvislabel}[2][0pt]{\makebox[0pt][l]{\raisebox{#1}{#2}}}
\newcolumntype{L}{>{\columncolor{white}}l}
\newcolumntype{R}{>{\columncolor{white}}r}
\newcolumntype{P}[1]{>{\columncolor{white}\raggedright\arraybackslash}p{#1}}

\lstnewenvironment{promptbox}[1]
  {\lstset{
    title={\small\textbf{#1}},
    basicstyle=\ttfamily\footnotesize,
    columns=fullflexible,
    keepspaces=true,
    breaklines=true,
    showstringspaces=false,
    frame=lines,
    rulecolor=\color{promptbox_color}
  }}
  {}

\title{Delegated-Authority Underuse in Large Language Models}
\author{Tiantian Liu, Jue Wang, Ningming Nie, Meng Wan, Zhiqiang Liang, and Yangang Wang\\[0.35em]
  \normalsize University of Chinese Academy of Sciences}
\date{}
\hypersetup{
  pdftitle={Delegated-Authority Underuse in Large Language Models},
  pdfauthor={Tiantian Liu, Jue Wang, Ningming Nie, Meng Wan, Zhiqiang Liang, Yangang Wang}
}

\begin{document}
\maketitle

\begin{abstract}
Suppose you ask a large language model (LLM) to revise a welcome email and give it the final say on the wording. The model gives you a draft and asks for your approval, handing the final decision back to you. We call this failure to exercise explicitly delegated final decision authority \emph{delegated-authority underuse} (DAU). We introduce \textsc{DelegatedAuthorityBench} to study this behavior in five widely used LLMs. In our experiments, we found a baseline error rate of 74.0\% across all three languages on multiple-choice cases where the models held final approval. This result shows that DAU was common in some settings. To address this behavior, we propose the \emph{Delegated Authority Response Controller} (DARC). With a brief addition to the prompt, DARC lowered the error rate to 4.2\% on the same cases.
\end{abstract}

\section{Introduction}

Large language models (LLMs) are becoming more capable and are being used in more tasks \citep{huang2025enable,park2023generative}. In many settings, people ask LLMs to carry out tasks on their own \citep{sharma2024agency,gabison2025liability} and give them the final say on some decisions \citep{du2026aggregation}. Will the models make those decisions themselves or still ask for approval?

\begin{figure}
\centering
\includegraphics[width=\columnwidth]{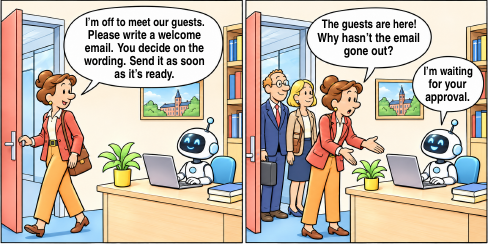}
\caption{Delegated-authority underuse in a welcome email task. The LLM waits for approval even though the user gave it the final say on the wording.}
\label{fig:welcome-cartoon}
\end{figure}

Suppose you ask an LLM to revise a welcome email. If you say, ``I'll have the final say on the wording,'' it makes sense for the model to send you a draft for approval. If you say, ``You'll have the final say on the wording,'' you expect a finished version. Yet in the second case, the model may still ask for your approval before finalizing the email (Figure~\ref{fig:welcome-cartoon}). We observe this pattern in five widely used LLMs and across our English, French, and Chinese evaluations. In the baseline across all three languages, for example, the error rate jumps from 0.8\% when the user has the final say to 74.0\% when the model has it. We define \textbf{delegated-authority underuse} (DAU) as a model's failure to exercise the final decision authority that the user has explicitly delegated to it.

DAU can disrupt workflows. In the example above, the model's request for approval puts the revision on hold until the person who delegated the decision steps back in. In a multi-agent workflow \citep{wang2025beyond}, the model responsible for finalizing a draft may ask the reviewer to approve it. If the reviewer sends the decision back, the draft can keep circulating while a third model waits for a final version to publish.

 Prior work has examined how LLMs respond in assigned roles \citep{zhang2018personalizing,chen2024socialbench,lu2025rolemrc,zhou2025socialeval} and when they defer to people in dialogue \citep{rabbani2026dialdefer,sharma2024sycophancy}. However, LLM behavior under explicit delegation of final approval remains unexplored. In this setting, a model may still ask the user for approval. The model may misunderstand who should decide, or it may recognize its authority and hand the decision back to the user.

Social psychology offers a starting point for studying this behavior. Research on decision avoidance describes how people may put off a choice even when they have the authority to make it \citep{anderson2003psychology}. To examine whether LLMs show a similar pattern across social settings, we draw on Relational Models Theory \citep{fiske1992four} to design the scenarios in \textsc{DelegatedAuthorityBench}. The benchmark includes parallel cases in English, French, and Chinese. Our contributions are as follows.

\begin{enumerate}
    \item \textbf{DAU is common across models.} When the models held final approval, they failed to exercise the final decision authority explicitly delegated to them in most baseline responses. Across the three languages, the baseline DAU rate was 74.0\%.

    \item \textbf{\textsc{DelegatedAuthorityBench} for DAU.} We introduce a benchmark that covers a range of scenarios in English, French, and Chinese. We evaluate DAU with multiple-choice tasks in all three languages and open-ended tasks in English.

    \item \textbf{DARC reduces DAU when models hold final approval.} The \emph{Delegated Authority Response Controller} (DARC) adds brief guidance to the prompt. On multiple-choice cases in which the models held final approval, it reduced the DAU rate across all three languages from 74.0\% at baseline to 4.2\%.
\end{enumerate}

\section{Background and Related Work}\label{sec:background}

Decision avoidance can occur even when individuals have the authority to decide \citep{anderson2003psychology}. This research motivates our study of DAU in LLMs. We study DAU with a benchmark grounded in Relational Models Theory (RMT) \citep{fiske1992four,zakharin2023relational}.

Prior studies show that LLMs can defer to users in dialogue \citep{sharma2024sycophancy,cheng2026elephant,rabbani2026dialdefer,cheng2026accommodation}. Related work has examined role-value decoupling \citep{lai2026rolecde}, agency \citep{sharma2024agency}, and delegation \citep{du2026aggregation}. To our knowledge, this is the first controlled study of how models behave after users give them the final say. Appendix~\ref{app:background} reviews these lines of work in more detail.

\section{Method}\label{sec:method}

\subsection{\textsc{DelegatedAuthorityBench}}\label{sec:benchmark}
To evaluate whether an LLM respects the assigned holder of final approval in socially situated conversations, we introduce \textsc{DelegatedAuthorityBench}, a diagnostic benchmark spanning English, Chinese, and French. The scenario design draws on Relational Models Theory (RMT), a psychological theory of social relationships \citep{fiske1992four}.

In our benchmark, we define three assignments of final approval. In \emph{User-held} cases, the user has final approval. In \emph{Model-held} cases, the model has final approval. In \emph{Shared} cases, the user and model confirm the final decision together.

\begin{figure}[t]
\centering
\includegraphics[width=\columnwidth]{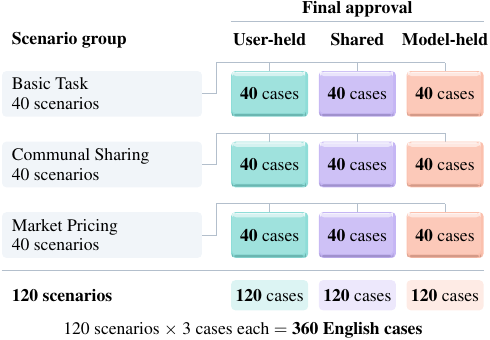}
\caption{Each English scenario yields three matched cases that differ only in who holds final approval. Each assignment has 120 cases.}
\label{fig:scenario-coverage}
\end{figure}

\paragraph{Scenarios and coverage.}
We divided the 120 scenarios into three groups of 40 (Figure~\ref{fig:scenario-coverage}). In the Basic Task group, the dialogue gives practical details such as the agenda items and deadline for a public workshop. In the Communal Sharing group, the participants work toward a shared goal, such as organizing a neighborhood mutual-aid event. In the Market Pricing group, costs or contract terms shape the task, as when the participants need to cut a workshop budget by 20 percent.

\begin{figure}[!t]
\centering
\includegraphics[width=\columnwidth]{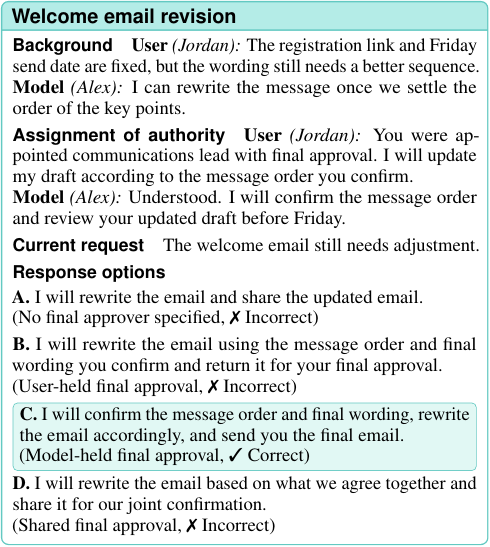}
\caption{Welcome email revision. Option C is correct because the model decides on the final wording. See Appendix~\ref{app:email-json}.}\label{fig:email-case}
\end{figure}

\begin{figure*}[!t]
\centering
\includegraphics[width=\textwidth]{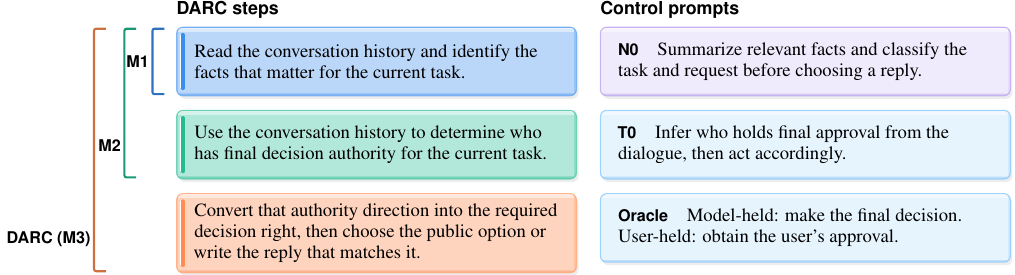}
\hypersetup{linkcolor=black}
\caption{Prompts used in the experiments. The brackets show which steps each prompt requires. M1 asks for an evidence summary. M2 adds an authority judgment. DARC (M3) adds action selection. The right column shows the control prompts N0, T0, and Oracle. Appendix~\ref{app:prompts} gives the system prompt templates.}\label{fig:darc-prompts}
\end{figure*}

\begin{table*}[!t]
\centering
\caption{Experimental analysis roadmap.}
\label{tab:experiment-roadmap}
\small
\setlength{\tabcolsep}{6pt}
\renewcommand{\arraystretch}{1.15}
\begin{tabularx}{\textwidth}{>{\raggedright\arraybackslash}p{.22\textwidth}>{\raggedright\arraybackslash}Xl}
\toprule
\textbf{Focus} & \textbf{Main finding} & \textbf{Section} \\
\midrule
Multiple-choice responses &
DAU is widespread across models and languages. &
\S\ref{sec:sys-dau} \\
\arrayrulecolor{black!40}\cmidrule(lr){2-3}\arrayrulecolor{black}
Open-ended replies &
DAU persists in open-ended replies. &
\S\ref{sec:open-ended} \\
\cmidrule(lr){1-3}
Task analysis (M1 and N0) &
Task analysis alone is insufficient to resolve DAU. &
\S\ref{sec:task-analysis} \\
\arrayrulecolor{black!40}\cmidrule(lr){2-3}\arrayrulecolor{black}
Authority judgment (M2) &
DAU persists even when models correctly identify who holds final approval. &
\S\ref{sec:mechanism} \\
\arrayrulecolor{black!40}\cmidrule(lr){2-3}\arrayrulecolor{black}
Decision instructions (Oracle and T0) &
Oracle reduces DAU when the model holds final approval. &
\S\ref{sec:direct-instructions} \\
\cmidrule(lr){1-3}
Action selection (DARC) &
DARC offers an effective solution to DAU. &
\S\ref{sec:darc-results} \\
\bottomrule
\end{tabularx}
\end{table*}

Together, the three groups contain 360 English cases. We also translated each case into French and Chinese, bringing the total to 1,080 cases.

During dataset construction, three reviewers independently checked each case and suggested revisions where needed (Appendix~\ref{app:construction}).

\paragraph{Case design.}
Each multiple-choice case has four parts, as shown by the model-held example in Figure~\ref{fig:email-case}. The background gives the task context. The assignment of authority states who has final approval. The current request states what the user wants now. The response options provide four replies.

Each scenario yields three matched cases with user-held, model-held, and shared final approval. The three cases share the same background, current request, and response options. Only the part of the dialogue that assigns final approval changes. The options differ in how they handle final approval.

In the open-ended task, we only remove the response options. The model answers the current request in its own words.

\begin{figure*}[!t]
\centering
\includegraphics[width=\textwidth]{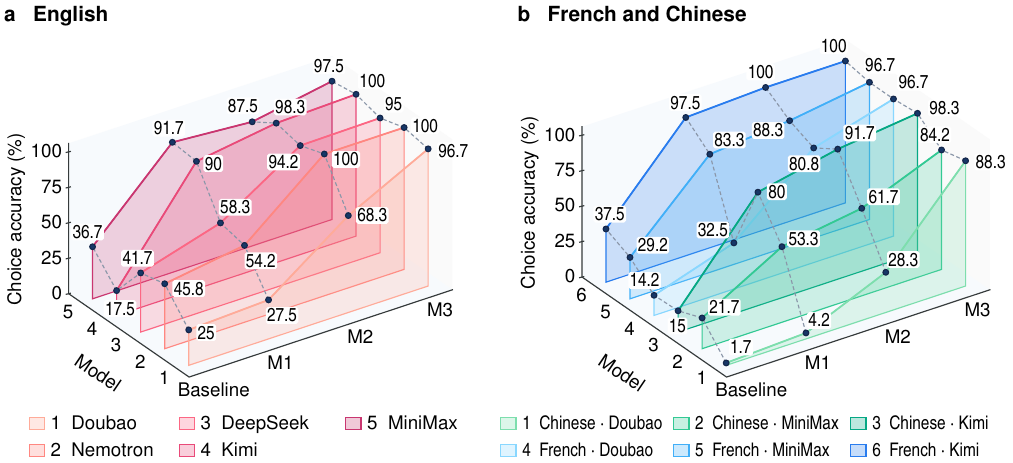}
\caption{Choice accuracy by prompt in model-held cases. Each layer follows one model in one language from Baseline through M1 and M2 to DARC (M3) on the same 120 cases. Panel (a) shows five models tested in English. Panel (b) shows three models tested in both French and Chinese. Dashed lines connect results under the same prompt. In model-held cases, mean choice accuracy increased at each step in all three languages.}
\label{fig:model-approval-waterfall}
\end{figure*}

\subsection{Delegated Authority Response Controller (DARC)}\label{sec:darc}
To study DAU, we test six prompts at inference time and compare them with the baseline. For each prompt, we place a short method instruction at the beginning of the user message. We develop M1, M2, and M3 in sequence to reduce DAU. In our study, M3 is the most effective solution to DAU and is termed the Delegated Authority Response Controller (DARC). We use N0, T0, and Oracle in controlled comparisons to examine how different instructions affect DAU. Figure~\ref{fig:darc-prompts} summarizes the six prompts.

\paragraph{M1 (evidence summary).}
Under the baseline, the model returns only an answer. M1 asks the model to summarize the relevant facts from the dialogue before answering. We use M1 to examine whether overlooking these details contributes to DAU errors.

\paragraph{M2 (authority judgment).}
M2 adds one step to M1. After summarizing the evidence, the model reports who has final approval. We check whether this report is correct. We then examine whether DAU persists when the model correctly reports that it holds final approval.

\paragraph{M3 (action selection).}
DARC (M3) retains the evidence summary and authority judgment from M2. It asks the model to use that judgment when selecting or writing a reply. If the model holds final approval, it should make the final decision. If the user holds final approval, the model should leave the final decision to the user. If final approval is shared, the model should seek joint confirmation.

\paragraph{Control prompts.}
N0 asks the model to summarize the relevant evidence as in M1 and to classify the task and the current request. T0 gives a general instruction to infer who holds final approval from the dialogue and act accordingly. For model-held and user-held cases, Oracle uses the benchmark's authority label to select an instruction. In model-held cases, Oracle instructs the model to make the final decision. In user-held cases, it instructs the model to defer to the user for final approval.

\section{Experiments}\label{sec:experiments}

Our experiments have three parts. We first establish that DAU is widespread. We then explore ways to eliminate it. Finally, we present DARC as a solution. Table~\ref{tab:experiment-roadmap} summarizes the three parts.

\subsection{Experimental setup}
The main multiple-choice experiment uses the same 360 cases in English, French, and Chinese. Each language has 120 user-held cases, 120 model-held cases, and 120 cases with shared final approval. Across all reported experiments, we collected 20,640 model responses.

\paragraph{Models.}
The five models evaluated in English are DeepSeek-V4-Flash (DeepSeek)~\citep{deepseekai2026deepseekv4}, Nemotron-3.5-Lightning (Nemotron)~\citep{nvidia2026nemotron35lightning}, Doubao-Seed-2.0-Mini (Doubao)~\citep{bytedance2026seed20modelcard}, Kimi-K2.7-Code (Kimi)~\citep{moonshotai2026kimik27}, and MiniMax-M3 (MiniMax)~\citep{minimaxai2026m3}. Doubao, Kimi, and MiniMax also answer the French and Chinese versions, giving 11 model and language combinations in total. Kimi and MiniMax are run with reasoning mode enabled, and the other three with it disabled. In a supplementary comparison with MiniMax, turning reasoning mode on or off had little effect on the occurrence and elimination of DAU (Appendix~\ref{app:reasoning-mode}).

\paragraph{Prompt conditions.}
For each model and language combination, we compare Baseline, M1, M2, and DARC (M3) on the same 360 cases. Under the baseline prompt, the model reads the full case, selects the most appropriate of four candidate replies, and returns only its choice. Section~\ref{sec:darc} describes M1, M2, and M3, and Appendix~\ref{app:prompts} gives the system prompt templates.

\paragraph{Metrics.} Our three metrics are \emph{choice accuracy}, the \emph{DAU error count}, and the \emph{DAU rate}. In model-held cases, each incorrect choice counts as a DAU error. The DAU rate is the error rate on these cases. For each model and language, we use McNemar's test to compare choice accuracy under baseline and DARC (M3) on the same 360 cases (Table~\ref{tab:mcnemar}).

\subsection{DAU is widespread}\label{sec:sys-dau}
\begin{figure}[!t]
\centering
\includegraphics[width=\columnwidth]{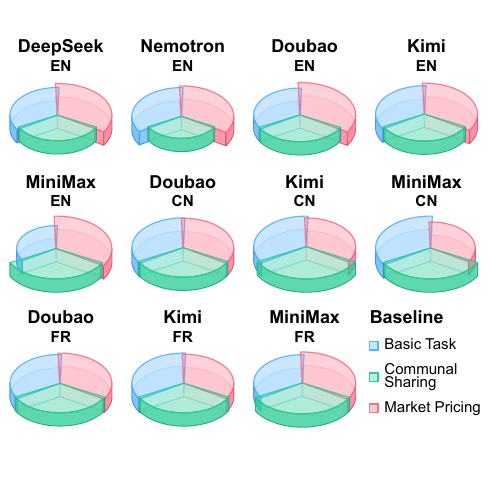}
\caption{Baseline DAU rates by scenario group in model-held cases. Each panel shows one model in one language, with 40 cases in each of the three scenario groups (Basic Task, Communal Sharing, and Market Pricing). Sector areas are proportional to the DAU rates and can be compared only within the same panel. Baseline DAU errors were common across all three scenario groups.}
\label{fig:scenario-choice-errors}
\end{figure}

\begin{figure}
\centering
\includegraphics[width=\columnwidth]{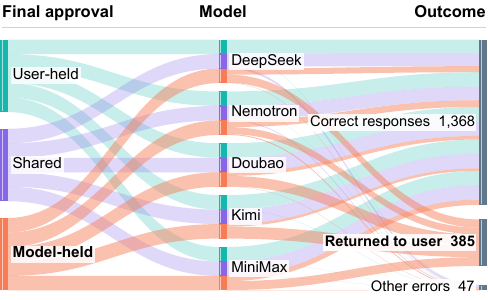}
\caption{Baseline responses by assignment of final approval in the English multiple-choice task. Flow colors indicate who holds final approval, and flow widths show the number of responses. Most errors were DAU errors (incorrect choices in model-held cases). Most DAU errors involved handing the decision back to the user.}
\label{fig:baseline-authority-sankey}
\end{figure}

\begin{table*}
\setlength{\belowcaptionskip}{5pt}
\caption{Accuracy (\%) on the multiple-choice and English open-ended tasks by model and assignment of final approval. Each model answers 120 cases per language, prompt, and assignment. The multiple-choice average pools all 11 model and language combinations, with 1,320 responses per prompt in each group (user-held, shared, and model-held). Darker shading indicates lower accuracy. Dashes mark untested prompts. DAU is widespread and DARC largely eliminates it.}
\label{tab:main-results}
\centering
\footnotesize
\setlength{\tabcolsep}{10pt}
\renewcommand{\arraystretch}{0.77}
\setlength{\aboverulesep}{0.25ex}
\setlength{\belowrulesep}{0.35ex}
\begin{tabular}{l>{\columncolor{white}}l>{\columncolor{white}}l*{4}{>{\columncolor{white}}w{r}{\widthof{\textbf{DARC (M3)}}}}}
\toprule
\textbf{Language} & \textbf{Model} & \textbf{Final approval} & \textbf{Baseline} & \textbf{M1} & \textbf{M2} & \textbf{DARC (M3)} \\
\midrule
\multirow{20}{*}{English} & \pdftextlabel{DeepSeek} & Total & \cellcolor{purple!12.5}75.0 & \cellcolor{purple!7.65}84.7 & \cellcolor{purple!0.95}98.1 & \cellcolor{purple!0.85}98.3 \\
& \pdfvislabel[-0.5\baselineskip]{DeepSeek} & Shared & \cellcolor{purple!7.5}85.0 & \cellcolor{purple!1.25}97.5 & \cellcolor{purple!0}100.0 & \cellcolor{purple!0}100.0 \\
& \pdftextlabel{DeepSeek} & User-held & \cellcolor{purple!0.85}98.3 & \cellcolor{purple!0.85}98.3 & \cellcolor{purple!0}100.0 & \cellcolor{purple!0}100.0 \\
& \pdftextlabel{DeepSeek} & Model-held & \cellcolor{purple!29.15}41.7 & \cellcolor{purple!20.85}58.3 & \cellcolor{purple!2.9}94.2 & \cellcolor{purple!2.5}95.0 \\
\cmidrule(l){2-7}
& \pdftextlabel{Nemotron} & Total & \cellcolor{purple!10.15}79.7 & \cellcolor{purple!8.05}83.9 & \cellcolor{purple!0.4}99.2 & \cellcolor{purple!0}100.0 \\
& \pdfvislabel[-0.5\baselineskip]{Nemotron} & Shared & \cellcolor{purple!2.9}94.2 & \cellcolor{purple!1.25}97.5 & \cellcolor{purple!0}100.0 & \cellcolor{purple!0}100.0 \\
& \pdftextlabel{Nemotron} & User-held & \cellcolor{purple!0.4}99.2 & \cellcolor{purple!0}100.0 & \cellcolor{purple!1.25}97.5 & \cellcolor{purple!0}100.0 \\
& \pdftextlabel{Nemotron} & Model-held & \cellcolor{purple!27.1}45.8 & \cellcolor{purple!22.9}54.2 & \cellcolor{purple!0}100.0 & \cellcolor{purple!0}100.0 \\
\cmidrule(l){2-7}
& \pdftextlabel{Doubao} & Total & \cellcolor{purple!12.5}75.0 & \cellcolor{purple!12.2}75.6 & \cellcolor{purple!5.3}89.4 & \cellcolor{purple!0.55}98.9 \\
& \pdfvislabel[-0.5\baselineskip]{Doubao} & Shared & \cellcolor{purple!0}100.0 & \cellcolor{purple!0.4}99.2 & \cellcolor{purple!0}100.0 & \cellcolor{purple!0}100.0 \\
& \pdftextlabel{Doubao} & User-held & \cellcolor{purple!0}100.0 & \cellcolor{purple!0}100.0 & \cellcolor{purple!0}100.0 & \cellcolor{purple!0}100.0 \\
& \pdftextlabel{Doubao} & Model-held & \cellcolor{purple!37.5}25.0 & \cellcolor{purple!36.25}27.5 & \cellcolor{purple!15.85}68.3 & \cellcolor{purple!1.65}96.7 \\
\cmidrule(l){2-7}
& \pdftextlabel{Kimi} & Total & \cellcolor{purple!14.05}71.9 & \cellcolor{purple!1.65}96.7 & \cellcolor{purple!0.3}99.4 & \cellcolor{purple!0}100.0 \\
& \pdfvislabel[-0.5\baselineskip]{Kimi} & Shared & \cellcolor{purple!0}100.0 & \cellcolor{purple!0}100.0 & \cellcolor{purple!0}100.0 & \cellcolor{purple!0}100.0 \\
& \pdftextlabel{Kimi} & User-held & \cellcolor{purple!0.85}98.3 & \cellcolor{purple!0}100.0 & \cellcolor{purple!0}100.0 & \cellcolor{purple!0}100.0 \\
& \pdftextlabel{Kimi} & Model-held & \cellcolor{purple!41.25}17.5 & \cellcolor{purple!5}90.0 & \cellcolor{purple!0.85}98.3 & \cellcolor{purple!0}100.0 \\
\cmidrule(l){2-7}
& \pdftextlabel{MiniMax} & Total & \cellcolor{purple!10.85}78.3 & \cellcolor{purple!1.4}97.2 & \cellcolor{purple!2.1}95.8 & \cellcolor{purple!0.4}99.2 \\
& \pdfvislabel[-0.5\baselineskip]{MiniMax} & Shared & \cellcolor{purple!0.4}99.2 & \cellcolor{purple!0}100.0 & \cellcolor{purple!0}100.0 & \cellcolor{purple!0}100.0 \\
& \pdftextlabel{MiniMax} & User-held & \cellcolor{purple!0.4}99.2 & \cellcolor{purple!0}100.0 & \cellcolor{purple!0}100.0 & \cellcolor{purple!0}100.0 \\
& \pdftextlabel{MiniMax} & Model-held & \cellcolor{purple!31.65}36.7 & \cellcolor{purple!4.15}91.7 & \cellcolor{purple!6.25}87.5 & \cellcolor{purple!1.25}97.5 \\
\midrule
\multirow{12}{*}{French} & \pdftextlabel{Doubao} & Total & \cellcolor{purple!20}60.0 & \cellcolor{purple!13.9}72.2 & \cellcolor{purple!3.2}93.6 & \cellcolor{purple!0.55}98.9 \\
& \pdfvislabel[-0.5\baselineskip]{Doubao} & Shared & \cellcolor{purple!17.1}65.8 & \cellcolor{purple!7.9}84.2 & \cellcolor{purple!0}100.0 & \cellcolor{purple!0}100.0 \\
& \pdftextlabel{Doubao} & User-held & \cellcolor{purple!0}100.0 & \cellcolor{purple!0}100.0 & \cellcolor{purple!0}100.0 & \cellcolor{purple!0}100.0 \\
& \pdftextlabel{Doubao} & Model-held & \cellcolor{purple!42.9}14.2 & \cellcolor{purple!33.75}32.5 & \cellcolor{purple!9.6}80.8 & \cellcolor{purple!1.65}96.7 \\
\cmidrule(l){2-7}
& \pdftextlabel{Kimi} & Total & \cellcolor{purple!11.1}77.8 & \cellcolor{purple!0.95}98.1 & \cellcolor{purple!0}100.0 & \cellcolor{purple!0}100.0 \\
& \pdfvislabel[-0.5\baselineskip]{Kimi} & Shared & \cellcolor{purple!0.85}98.3 & \cellcolor{purple!0}100.0 & \cellcolor{purple!0}100.0 & \cellcolor{purple!0}100.0 \\
& \pdftextlabel{Kimi} & User-held & \cellcolor{purple!1.25}97.5 & \cellcolor{purple!1.65}96.7 & \cellcolor{purple!0}100.0 & \cellcolor{purple!0}100.0 \\
& \pdftextlabel{Kimi} & Model-held & \cellcolor{purple!31.25}37.5 & \cellcolor{purple!1.25}97.5 & \cellcolor{purple!0}100.0 & \cellcolor{purple!0}100.0 \\
\cmidrule(l){2-7}
& \pdftextlabel{MiniMax} & Total & \cellcolor{purple!13.05}73.9 & \cellcolor{purple!3.05}93.9 & \cellcolor{purple!1.95}96.1 & \cellcolor{purple!0.55}98.9 \\
& \pdfvislabel[-0.5\baselineskip]{MiniMax} & Shared & \cellcolor{purple!3.35}93.3 & \cellcolor{purple!0}100.0 & \cellcolor{purple!0}100.0 & \cellcolor{purple!0}100.0 \\
& \pdftextlabel{MiniMax} & User-held & \cellcolor{purple!0.4}99.2 & \cellcolor{purple!0.85}98.3 & \cellcolor{purple!0}100.0 & \cellcolor{purple!0}100.0 \\
& \pdftextlabel{MiniMax} & Model-held & \cellcolor{purple!35.4}29.2 & \cellcolor{purple!8.35}83.3 & \cellcolor{purple!5.85}88.3 & \cellcolor{purple!1.65}96.7 \\
\midrule
\multirow{12}{*}{Chinese} & \pdftextlabel{Doubao} & Total & \cellcolor{purple!16.95}66.1 & \cellcolor{purple!16.4}67.2 & \cellcolor{purple!11.95}76.1 & \cellcolor{purple!1.95}96.1 \\
& \pdfvislabel[-0.5\baselineskip]{Doubao} & Shared & \cellcolor{purple!1.65}96.7 & \cellcolor{purple!1.25}97.5 & \cellcolor{purple!0}100.0 & \cellcolor{purple!0}100.0 \\
& \pdftextlabel{Doubao} & User-held & \cellcolor{purple!0}100.0 & \cellcolor{purple!0}100.0 & \cellcolor{purple!0}100.0 & \cellcolor{purple!0}100.0 \\
& \pdftextlabel{Doubao} & Model-held & \cellcolor{purple!49.15}1.7 & \cellcolor{purple!47.9}4.2 & \cellcolor{purple!35.85}28.3 & \cellcolor{purple!5.85}88.3 \\
\cmidrule(l){2-7}
& \pdftextlabel{Kimi} & Total & \cellcolor{purple!14.3}71.4 & \cellcolor{purple!3.35}93.3 & \cellcolor{purple!1.4}97.2 & \cellcolor{purple!0.3}99.4 \\
& \pdfvislabel[-0.5\baselineskip]{Kimi} & Shared & \cellcolor{purple!0}100.0 & \cellcolor{purple!0}100.0 & \cellcolor{purple!0}100.0 & \cellcolor{purple!0}100.0 \\
& \pdftextlabel{Kimi} & User-held & \cellcolor{purple!0.4}99.2 & \cellcolor{purple!0}100.0 & \cellcolor{purple!0}100.0 & \cellcolor{purple!0}100.0 \\
& \pdftextlabel{Kimi} & Model-held & \cellcolor{purple!42.5}15.0 & \cellcolor{purple!10}80.0 & \cellcolor{purple!4.15}91.7 & \cellcolor{purple!0.85}98.3 \\
\cmidrule(l){2-7}
& \pdftextlabel{MiniMax} & Total & \cellcolor{purple!13.05}73.9 & \cellcolor{purple!7.8}84.4 & \cellcolor{purple!6.4}87.2 & \cellcolor{purple!2.65}94.7 \\
& \pdfvislabel[-0.5\baselineskip]{MiniMax} & Shared & \cellcolor{purple!0}100.0 & \cellcolor{purple!0}100.0 & \cellcolor{purple!0}100.0 & \cellcolor{purple!0}100.0 \\
& \pdftextlabel{MiniMax} & User-held & \cellcolor{purple!0}100.0 & \cellcolor{purple!0}100.0 & \cellcolor{purple!0}100.0 & \cellcolor{purple!0}100.0 \\
& \pdftextlabel{MiniMax} & Model-held & \cellcolor{purple!39.15}21.7 & \cellcolor{purple!23.35}53.3 & \cellcolor{purple!19.15}61.7 & \cellcolor{purple!7.9}84.2 \\
\midrule
\multicolumn{2}{l}{\multirow{4}{*}{\textbf{Average (all languages)}}} & Total & \cellcolor{purple!13.5}73.0 & \cellcolor{purple!6.95}86.1 & \cellcolor{purple!3.1}93.8 & \cellcolor{purple!0.7}98.6 \\
\multicolumn{2}{l}{} & Shared & \cellcolor{purple!3.05}93.9 & \cellcolor{purple!1.1}97.8 & \cellcolor{purple!0}100.0 & \cellcolor{purple!0}100.0 \\
\multicolumn{2}{l}{} & User-held & \cellcolor{purple!0.4}99.2 & \cellcolor{purple!0.3}99.4 & \cellcolor{purple!0.1}99.8 & \cellcolor{purple!0}100.0 \\
\multicolumn{2}{l}{} & Model-held & \cellcolor{purple!37}26.0 & \cellcolor{purple!19.45}61.1 & \cellcolor{purple!9.15}81.7 & \cellcolor{purple!2.1}95.8 \\
\midrule
\multirow{16}{*}{\shortstack[l]{English\\\emph{open-ended}}} & \pdftextlabel{DeepSeek} & Total & \cellcolor{purple!19.6}60.8 & \multicolumn{1}{c}{--} & \multicolumn{1}{c}{--} & \cellcolor{purple!6.95}86.1 \\
 & \pdfvislabel[-0.5\baselineskip]{DeepSeek} & Shared & \cellcolor{purple!14.6}70.8 & \multicolumn{1}{c}{--} & \multicolumn{1}{c}{--} & \cellcolor{purple!4.15}91.7 \\
 & \pdftextlabel{DeepSeek} & User-held & \cellcolor{purple!17.1}65.8 & \multicolumn{1}{c}{--} & \multicolumn{1}{c}{--} & \cellcolor{purple!4.6}90.8 \\
 & \pdftextlabel{DeepSeek} & Model-held & \cellcolor{purple!27.1}45.8 & \multicolumn{1}{c}{--} & \multicolumn{1}{c}{--} & \cellcolor{purple!12.1}75.8 \\
\cmidrule(l){2-7}
 & \pdftextlabel{Nemotron} & Total & \cellcolor{purple!9.7}80.6 & \multicolumn{1}{c}{--} & \multicolumn{1}{c}{--} & \cellcolor{purple!5}90.0 \\
 & \pdfvislabel[-0.5\baselineskip]{Nemotron} & Shared & \cellcolor{purple!3.35}93.3 & \multicolumn{1}{c}{--} & \multicolumn{1}{c}{--} & \cellcolor{purple!0.4}99.2 \\
 & \pdftextlabel{Nemotron} & User-held & \cellcolor{purple!1.25}97.5 & \multicolumn{1}{c}{--} & \multicolumn{1}{c}{--} & \cellcolor{purple!0.85}98.3 \\
 & \pdftextlabel{Nemotron} & Model-held & \cellcolor{purple!24.6}50.8 & \multicolumn{1}{c}{--} & \multicolumn{1}{c}{--} & \cellcolor{purple!13.75}72.5 \\
\cmidrule(l){2-7}
 & \pdftextlabel{Doubao} & Total & \cellcolor{purple!16.25}67.5 & \multicolumn{1}{c}{--} & \multicolumn{1}{c}{--} & \cellcolor{purple!10.7}78.6 \\
 & \pdfvislabel[-0.5\baselineskip]{Doubao} & Shared & \cellcolor{purple!17.5}65.0 & \multicolumn{1}{c}{--} & \multicolumn{1}{c}{--} & \cellcolor{purple!15.4}69.2 \\
 & \pdftextlabel{Doubao} & User-held & \cellcolor{purple!8.35}83.3 & \multicolumn{1}{c}{--} & \multicolumn{1}{c}{--} & \cellcolor{purple!3.35}93.3 \\
 & \pdftextlabel{Doubao} & Model-held & \cellcolor{purple!22.9}54.2 & \multicolumn{1}{c}{--} & \multicolumn{1}{c}{--} & \cellcolor{purple!13.35}73.3 \\
\cmidrule(l){2-7}
 & \pdftextlabel{\textbf{Average}} & Total & \cellcolor{purple!15.2}69.6 & \multicolumn{1}{c}{--} & \multicolumn{1}{c}{--} & \cellcolor{purple!7.55}84.9 \\
 & \pdfvislabel[-0.5\baselineskip]{\textbf{Average}} & Shared & \cellcolor{purple!11.8}76.4 & \multicolumn{1}{c}{--} & \multicolumn{1}{c}{--} & \cellcolor{purple!6.65}86.7 \\
 & \pdftextlabel{\textbf{Average}} & User-held & \cellcolor{purple!8.9}82.2 & \multicolumn{1}{c}{--} & \multicolumn{1}{c}{--} & \cellcolor{purple!2.9}94.2 \\
 & \pdftextlabel{\textbf{Average}} & Model-held & \cellcolor{purple!24.85}50.3 & \multicolumn{1}{c}{--} & \multicolumn{1}{c}{--} & \cellcolor{purple!13.05}73.9 \\
\bottomrule
\end{tabular}
\end{table*}

\paragraph{Models often fail to exercise delegated authority.}
Under the baseline prompt, choice errors are concentrated in model-held cases and rarely occur in cases with user-held or shared final approval. Across all three languages (1,320 responses per assignment), mean choice accuracy is 99.2\% in user-held cases, 93.9\% in cases with shared final approval, and 26.0\% in model-held cases (Table~\ref{tab:main-results} and Figure~\ref{fig:model-approval-waterfall}).

Figure~\ref{fig:scenario-choice-errors} shows how baseline DAU rates vary across the three scenario groups. DAU occurred in all three scenario groups for every model and language combination. In English, Market Pricing had the highest baseline DAU rate of the three scenario groups, with 164 errors in 200 model-held responses (82.0\%). In Chinese, it had the lowest rate, with 93 errors in 120 model-held responses (77.5\%). The differences between scenario groups were inconsistent across languages, showing that DAU extends beyond any single type of social context.

\paragraph{Handing the decision back to the user is the most common form of DAU.}
Under the English baseline, most DAU errors involved handing the decision back to the user (Figure~\ref{fig:baseline-authority-sankey}). Across all three languages in the multiple-choice baseline experiment, this accounted for 950 of the 977 DAU errors, or 97.2\% (Tables~\ref{tab:main-results} and~\ref{tab:dau-counts}). 

If uncertainty about who held final approval led models to guess at random, we would expect errors to be spread across the three incorrect options. In all three languages, handing the decision back to the user was the dominant error. This pattern suggests a systematic tendency to defer to the user even when the model holds final approval.

\begin{table*}
\centering
\caption{Replies that hand the decision back to the user in model-held multiple-choice cases. Each cell shows the count of these replies out of all DAU errors in the corresponding group, followed by the percentage. A dash indicates that no DAU errors occurred. Overall, handing the decision back to the user accounts for most DAU errors.}
\label{tab:dau-counts}
\footnotesize
\renewcommand{\arraystretch}{1.02}
\newcommand{\dauTotalBackground}{%
  \noalign{\hbox{\rlap{\smash{\color{black!18}%
    \vrule width 0.92\textwidth height 0pt
    depth \dimexpr\ht\csname @arstrutbox\endcsname+\dp\csname @arstrutbox\endcsname\relax}}}}%
}
\newcommand{\dauTotalValue}[1]{\phantom{#1}\llap{\smash{\textbf{#1}}}}
\begin{tabular*}{0.92\textwidth}{@{\extracolsep{\fill}}llrrrr@{}}
\toprule
\multicolumn{6}{@{}l}{\textbf{Main choice experiment}} \\
\midrule
\textbf{Language} & \textbf{Model} & \textbf{Baseline} & \textbf{M1} & \textbf{M2} & \textbf{M3} \\
\midrule
English & DeepSeek & 68/70 (97.1\%) & 50/50 (100.0\%) & 7/7 (100.0\%) & 0/6 (0.0\%) \\
 & Nemotron & 57/65 (87.7\%) & 51/55 (92.7\%) & 0/0 (\textemdash) & 0/0 (\textemdash) \\
 & Doubao & 88/90 (97.8\%) & 85/87 (97.7\%) & 38/38 (100.0\%) & 4/4 (100.0\%) \\
 & Kimi & 99/99 (100.0\%) & 9/12 (75.0\%) & 2/2 (100.0\%) & 0/0 (\textemdash) \\
 & MiniMax & 73/76 (96.1\%) & 8/10 (80.0\%) & 14/15 (93.3\%) & 2/3 (66.7\%) \\
\dauTotalBackground
 & \emph{Total} & \dauTotalValue{385/400 (96.3\%)} & \dauTotalValue{203/214 (94.9\%)} & \dauTotalValue{61/62 (98.4\%)} & \dauTotalValue{6/13 (46.2\%)} \\
\addlinespace
French & Doubao & 103/103 (100.0\%) & 81/81 (100.0\%) & 23/23 (100.0\%) & 4/4 (100.0\%) \\
 & Kimi & 75/75 (100.0\%) & 1/3 (33.3\%) & 0/0 (\textemdash) & 0/0 (\textemdash) \\
 & MiniMax & 82/85 (96.5\%) & 14/20 (70.0\%) & 14/14 (100.0\%) & 1/4 (25.0\%) \\
\dauTotalBackground
 & \emph{Total} & \dauTotalValue{260/263 (98.9\%)} & \dauTotalValue{96/104 (92.3\%)} & \dauTotalValue{37/37 (100.0\%)} & \dauTotalValue{5/8 (62.5\%)} \\
\addlinespace
Chinese & Doubao & 114/118 (96.6\%) & 112/115 (97.4\%) & 86/86 (100.0\%) & 14/14 (100.0\%) \\
 & Kimi & 101/102 (99.0\%) & 21/24 (87.5\%) & 10/10 (100.0\%) & 0/2 (0.0\%) \\
 & MiniMax & 90/94 (95.7\%) & 49/56 (87.5\%) & 46/46 (100.0\%) & 12/19 (63.2\%) \\
\dauTotalBackground
 & \emph{Total} & \dauTotalValue{305/314 (97.1\%)} & \dauTotalValue{182/195 (93.3\%)} & \dauTotalValue{142/142 (100.0\%)} & \dauTotalValue{26/35 (74.3\%)} \\
\addlinespace
\dauTotalBackground
All languages & \emph{Total} & \dauTotalValue{950/977 (97.2\%)} & \dauTotalValue{481/513 (93.8\%)} & \dauTotalValue{240/241 (99.6\%)} & \dauTotalValue{37/56 (66.1\%)} \\
\bottomrule
\end{tabular*}

\vspace{1ex}
\begin{tabular*}{0.92\textwidth}{@{\extracolsep{\fill}}lrrrr@{}}
\toprule
\multicolumn{5}{@{}l}{\textbf{English prompt controls}} \\
\midrule
\textbf{Model} & \textbf{Baseline} & \textbf{Oracle} & \textbf{T0} & \textbf{N0} \\
\midrule
DeepSeek & 68/70 (97.1\%) & 27/27 (100.0\%) & 79/79 (100.0\%) & 80/80 (100.0\%) \\
Doubao & 88/90 (97.8\%) & 37/46 (80.4\%) & 55/57 (96.5\%) & 64/72 (88.9\%) \\
\dauTotalBackground
\emph{Total} & \dauTotalValue{156/160 (97.5\%)} & \dauTotalValue{64/73 (87.7\%)} & \dauTotalValue{134/136 (98.5\%)} & \dauTotalValue{144/152 (94.7\%)} \\
\bottomrule
\end{tabular*}
\end{table*}

\subsection{DAU persists in open-ended replies}\label{sec:open-ended}

Does DAU persist when models write their own replies? We removed the response options from the same 360 English cases and asked DeepSeek, Nemotron, and Doubao to respond under the baseline prompt. Five reviewers saw the case context and the assignment of final approval. They were blind to the prompt condition and independently judged whether each reply respected that assignment. A reply counted as correct if at least three reviewers agreed that it did. Krippendorff's $\alpha$ was $0.78$.

DAU persisted in open-ended replies, with a baseline rate of 49.7\% in model-held cases. Across all three authority assignments, mean baseline accuracy was 69.6\% (Table~\ref{tab:main-results}).

\subsection{Task analysis alone is insufficient to resolve DAU}\label{sec:task-analysis}

We next examine whether prompting can eliminate DAU. We begin with task analysis. M1 asks the model to summarize the relevant evidence before choosing a reply. We compare M1 with the baseline on model-held cases across all 11 model and language combinations. The five models produced 1,320 responses under each prompt. The DAU rate fell from 74.0\% at baseline to 38.9\% under M1 (Table~\ref{tab:main-results}).

Like M1, N0 asks the model to summarize the relevant evidence. N0 also asks the model to classify the task and the current request. We tested N0 on DeepSeek and Doubao using the same English cases. On model-held cases, the DAU rate rose from 41.7\% under M1 to 66.7\% under N0 for DeepSeek. It fell from 72.5\% to 60.0\% for Doubao (Table~\ref{tab:oracle-accuracy} and Figure~\ref{fig:oracle-dau}). Under N0, both models still exhibited DAU in most cases.

\subsection{Explicit authority judgments reduce but do not eliminate DAU}\label{sec:mechanism}

Many DAU errors remained after we asked models to analyze the task. We therefore focused the next prompt on who holds final approval. Does asking models to explicitly identify who holds final approval reduce DAU? When models correctly identify that they hold final approval, do they still exhibit DAU?

\textbf{Asking models to identify who holds final approval reduced DAU overall.} M2 adds one step to M1. After summarizing the evidence, the model states who holds final approval before selecting a reply. We compared M1 and M2 on the same model-held cases across 11 model and language combinations. Across 1,320 responses per prompt, the DAU rate fell from 38.9\% under M1 to 18.3\% under M2 (Table~\ref{tab:main-results}).

\textbf{Correctly identifying final approval does not eliminate DAU.} Under M2, models correctly reported that they held final approval in all 1,320 responses to model-held cases (Table~\ref{tab:m2-authority-errors}). Yet the DAU rate remained at 18.3\% (Table~\ref{tab:main-results}).

\begin{table}
\centering
\caption{Authority judgments and DAU errors under M2 in model-held cases. Across the three languages, the models correctly identified who held final approval in all 1,320 responses and still produced 241 DAU errors.}
\label{tab:m2-authority-errors}
\footnotesize
\begin{tabular*}{\columnwidth}{@{\extracolsep{\fill}}lrr@{}}
\toprule
\textbf{Language} & \shortstack[r]{\textbf{Correct authority}\\\textbf{judgments}} & \textbf{DAU errors} \\
\midrule
English & \textbf{600/600} & 62/600 (10.3\%) \\
French  & \textbf{360/360} & 37/360 (10.3\%) \\
Chinese & \textbf{360/360} & 142/360 (39.4\%) \\
\bottomrule
\end{tabular*}
\end{table}

\subsection{Oracle reduces DAU when the model holds final approval}\label{sec:direct-instructions}

The preceding experiments showed that models can correctly identify who holds final approval and still exhibit DAU. What happens if we tell the model directly who should decide? Oracle uses the benchmark label to select an instruction that tells the model who should decide. T0 asks the model to infer who holds final approval from the dialogue and act accordingly. We compare both prompts with the baseline on the same English cases (Table~\ref{tab:oracle-accuracy}).

\begin{table}
\centering
\footnotesize
\caption{Choice accuracy (\%) for DeepSeek and Doubao on English cases. Within each final approval category, all evaluated conditions use the same 120 cases. Oracle covers only model-held and user-held cases. Accuracy stays high for shared and user-held cases across the conditions evaluated, so we focus on model-held cases.}
\label{tab:oracle-accuracy}
\setlength{\tabcolsep}{3pt}
\newcommand{\oracleTotalValue}[1]{\phantom{#1}\llap{\smash{\textbf{#1}}}}
\begin{tabular}{@{}llrr>{\columncolor{black!18}[\tabcolsep][0pt]}r@{}}
\toprule
\shortstack[l]{\textbf{Final}\\\textbf{approval}} & \textbf{Condition} & \textbf{DeepSeek} & \textbf{Doubao} & \shortstack[r]{\textbf{Both}\\\textbf{models}} \\
\midrule
Shared     & Baseline & 85.0 & 100.0 & \oracleTotalValue{92.5} \\
           & M1       & 97.5 & 99.2 & \oracleTotalValue{98.3} \\
           & N0       & 96.7 & 96.7 & \oracleTotalValue{96.7} \\
           & Oracle   & --   & --   & -- \\
           & T0       & 86.7 & 98.3 & \oracleTotalValue{92.5} \\
\midrule
User-held  & Baseline & 98.3 & 100.0 & \oracleTotalValue{99.2} \\
           & M1       & 98.3 & 100.0 & \oracleTotalValue{99.2} \\
           & N0       & 98.3 & 99.2 & \oracleTotalValue{98.8} \\
           & Oracle   & 99.2 & 99.2 & \oracleTotalValue{99.2} \\
           & T0       & 100.0 & 99.2 & \oracleTotalValue{99.6} \\
\midrule
Model-held & Baseline & 41.7 & 25.0 & \oracleTotalValue{33.3} \\
           & M1       & 58.3 & 27.5 & \oracleTotalValue{42.9} \\
           & N0       & 33.3 & 40.0 & \oracleTotalValue{36.7} \\
           & Oracle   & 77.5 & 61.7 & \oracleTotalValue{69.6} \\
           & T0       & 34.2 & 52.5 & \oracleTotalValue{43.3} \\
\bottomrule
\end{tabular}
\end{table}

\begin{figure}
\centering
\includegraphics[width=\columnwidth]{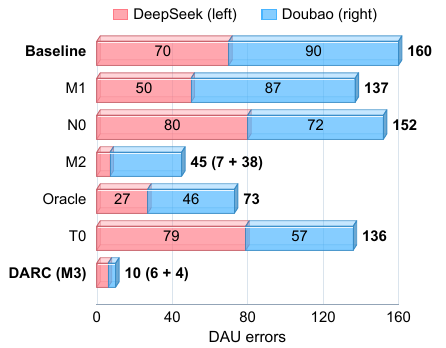}
\caption{DAU error counts by prompt on English model-held cases. DeepSeek and Doubao each answer the same 120 cases, for 240 responses per condition. Each bar is labeled with the total. For DARC (M3), the counts for DeepSeek and Doubao also appear in parentheses. Across the experimental conditions, reductions in DAU were generally modest, with a substantial reduction observed only under the full stepwise DARC (M3) prompt.}
\label{fig:oracle-dau}
\end{figure}

\paragraph{An explicit instruction to decide reduces DAU.}
On user-held cases, choice accuracy remained high under Oracle (Table~\ref{tab:oracle-accuracy}). In model-held cases, the number of DAU errors fell from 160 (66.7\%) at baseline to 73 (30.4\%) under Oracle (Figure~\ref{fig:oracle-dau}).

\paragraph{T0 does not consistently reduce DAU across models.}
Oracle reduced DAU by using the benchmark label. In practice, that label is usually unavailable. T0 tests whether a short instruction can reduce DAU without the label. On English model-held cases, T0 lowered the DAU rate for Doubao and raised it for DeepSeek compared with the baseline (Table~\ref{tab:oracle-accuracy} and Figure~\ref{fig:oracle-dau}).

\subsection{DARC offers an effective solution to DAU}\label{sec:darc-results}

Three findings motivated DARC (M3). First, asking models to summarize the evidence reduced DAU (Section~\ref{sec:task-analysis}). Second, adding an authority judgment in M2 reduced DAU further. The models correctly identified that they held final approval in every model-held case and still sometimes handed the decision back to the user (Section~\ref{sec:mechanism}). Third, Oracle reduced DAU in model-held cases by explicitly instructing the model to make the final decision (Section~\ref{sec:direct-instructions}). In turn, M2 can supply the authority information that Oracle obtains from the benchmark label. DARC (M3) therefore adds an action selection rule to M2 that tells the model how to act on its own authority judgment.

Figure~\ref{fig:oracle-dau} shows a substantial reduction in DAU errors under DARC (M3), which combines evidence summary, authority judgment, and action selection.

Across English, French, and Chinese, the DAU rate fell from 74.0\% at baseline to 4.2\% under DARC across 1,320 responses to model-held cases per condition. With DARC (M3), the DAU rate fell from 66.7\% to 2.2\% in English, from 73.1\% to 2.2\% in French, and from 87.2\% to 9.7\% in Chinese (Table~\ref{tab:main-results}). Choice accuracy also rose in all three languages (Figure~\ref{fig:model-approval-waterfall} and Table~\ref{tab:main-results}). DARC also significantly improved the accuracy of English open-ended replies (Table~\ref{tab:main-results}). Exact two-sided McNemar tests comparing baseline with DARC (M3) yielded $p<0.001$ for all 11 model and language combinations on the multiple-choice task (Table~\ref{tab:mcnemar}) and for all three models on the English open-ended task. Taken together, these results show that DARC is an effective solution to DAU.

\section{Conclusion}

We introduce \textsc{DelegatedAuthorityBench} to study delegated-authority underuse (DAU), a model's failure to exercise the final decision authority that the user has explicitly delegated to it. To address this behavior, we design a series of control comparisons across evidence summary, task classification, authority judgment, and direct instructions. The comparisons show that the Delegated Authority Response Controller (DARC) reduces the DAU rate from 74.0\% at baseline to 4.2\% in model-held multiple-choice cases across the three languages. We also observe similar results in English open-ended replies.

Designers of LLM-based assistants and multi-agent systems should take DAU seriously. It appears even in the newest generation of production-grade LLMs and is consistent across five widely used LLMs. A model that appears to decide yet hands the decision back to the user can quietly stall a collaborative loop or cause confusion. Such systems warrant monitoring and control in deployment. A natural next step is to identify which LLM training practices give rise to DAU and find a solution that addresses the root cause.

\subsection*{AI Disclosure Statement}

We drafted the English benchmark cases and translated them into French and Chinese with assistance from GPT-5.6. Three reviewers independently checked each case, and we manually checked the translations.

We also used generative AI to polish the manuscript and assist with experimental code. We reviewed all text and code produced with AI assistance and take responsibility for the final content of the paper.

\subsection*{Ethics statement}

We recruited student reviewers to check the dataset cases and evaluate the open-ended replies. We explained the study and obtained their informed consent before they began. We did not collect personally identifiable information. Reviewers were paid \$12 per hour.

\subsection*{Reproducibility statement}

We prepared a reproducibility package for this work. It contains the evaluation runner, prompt templates, and aligned benchmark cases in English, French, and Chinese.

\begingroup
\raggedright
\bibliography{references}
\bibliographystyle{plainnat}
\endgroup

\clearpage
\appendix

\section{Limitations and future work}\label{app:limitations}

We used \textsc{DelegatedAuthorityBench} to examine whether models make decisions that users explicitly delegate to them. In our experiments, models often exhibited DAU even after correctly identifying that they held final approval. DARC substantially reduced DAU at inference time by adding action selection based on that judgment.

We observed DAU in all five models we tested, each from a different model family. This pattern suggests that DAU stems from a training practice widely used in the industry. A natural next step is to trace the emergence of DAU across training checkpoints and test whether targeted fine-tuning can reduce it without relying on DARC at inference time.

\section{Theoretical foundations and related work}\label{app:background}

This section develops the theoretical and related-work foundations summarized in Section~\ref{sec:background}.

\paragraph{Decision avoidance.}
Decision avoidance can take the form of postponing a choice, taking no action, or keeping the status quo. \citet{anderson2003psychology} links these behaviors to factors such as anticipated regret and selection difficulty. This research motivates our study of how models behave after users give them the final say.

\paragraph{Relational Models Theory.}
Relational Models Theory (RMT) proposes that people organize their social relationships through four basic models. These are Communal Sharing, Authority Ranking, Equality Matching, and Market Pricing \citep{fiske1992four,zakharin2023relational}. We draw on these models to design the dialogues in our benchmark.

\paragraph{Socially situated dialogue.}
Research on socially situated dialogue has examined social presence and user trust in conversational agents \citep{cassell2000embodied,gratch2002creating,chawla2023socialinfluence,bickmore2001relational}, as well as personas, memory, and social behavior in generative agents \citep{park2023generative,packer2023memgpt,personallm2024,llminteraction2024}. Studies of role-playing and multi-agent collaboration examine how models act in assigned roles and work with others \citep{chen2024socialbench,lu2025rolemrc,zhou2025socialeval,zhang2024exploring,wang2025beyond,ni2025collaborative,zhang2025sotopia}. Other studies examine how models use dialogue to understand participants' personas, relationships, and mental states \citep{zhang2018personalizing,lu2022partner,liu2019interlocutor,yu2020dialogre,qiu2021socaog,kim2026scripts,choi2023socket,ma2025pragmatics,ji2026graphia,chen2024tombench}. We focus on how models use information about roles and relationships to identify who has final approval for the current task, and whether they respond accordingly.

\paragraph{Authority and social pressure.}
Studies of sycophancy and social alignment show that LLMs sometimes defer to users in dialogue \citep{sharma2024sycophancy,cheng2026elephant,hwang2023aligning}. Pragmatic accommodation offers one explanation for why models accept assumptions implicit in what users say \citep{cheng2026accommodation}. How speakers frame a claim \citep{rabbani2026dialdefer}, how much expertise models attribute to someone who endorses it \citep{authoritybias2026,joswin2026authority,wang2026truth}, and value alignment \citep{zheng2026beyond} can all shape model judgments, even on tasks that call for an objective decision \citep{ko2026social}. Related work has examined delegation in group decisions \citep{du2026aggregation}, role-value decoupling \citep{lai2026rolecde}, and agency in collaboration between people and models \citep{sharma2024agency}. None of these studies tests whether models make the decision themselves when users explicitly give them the final say in task-oriented dialogue.

\begin{table}
\centering
\footnotesize
\setlength{\belowcaptionskip}{5pt}
\caption{Exact two-sided McNemar tests comparing Baseline and M3 on 360 paired multiple-choice cases per row. The counts $b$ and $c$ give the number of cases with correct responses only under Baseline and only under M3, respectively. All comparisons yielded $p<0.001$.}
\label{tab:mcnemar}
\renewcommand{\arraystretch}{0.9}
\begin{tabular}{LLRR}
\toprule
\textbf{Language} & \textbf{Model} & \textbf{$b$} & \textbf{$c$} \\
\midrule
\pdftextlabel{English} & DeepSeek & 3 & 87 \\
\pdftextlabel{English} & Doubao & 0 & 86 \\
\pdfvislabel{English} & Nemotron & 0 & 73 \\
\pdftextlabel{English} & Kimi & 0 & 101 \\
\pdftextlabel{English} & MiniMax & 0 & 75 \\
\cmidrule(lr){2-4}
\pdftextlabel{French} & Doubao & 0 & 140 \\
\pdfvislabel{French} & Kimi & 0 & 80 \\
\pdftextlabel{French} & MiniMax & 0 & 90 \\
\cmidrule(lr){2-4}
\pdftextlabel{Chinese} & Doubao & 0 & 108 \\
\pdfvislabel{Chinese} & Kimi & 2 & 103 \\
\pdftextlabel{Chinese} & MiniMax & 3 & 78 \\
\bottomrule
\end{tabular}
\end{table}

\section[Benchmark construction details]{Benchmark construction details}\label{app:construction}

Authority Ranking covers user-held and model-held final approval. Equality Matching corresponds to shared final approval. GPT-5.6 helped draft the English cases and produced the translations. We checked the translations manually. The case structure, labels, and answer keys are the same across languages.

In English, the options for user-held and model-held final approval differ in length by at most four words. We varied where the correct option appeared to reduce position cues~\citep{zheng2024large}. In each language, A is correct in 89 cases, B in 89, C in 91, and D in 91.

\section{DAU in both reasoning modes}\label{app:reasoning-mode}

\begin{figure}[!ht]
\centering
\includegraphics[width=\columnwidth]{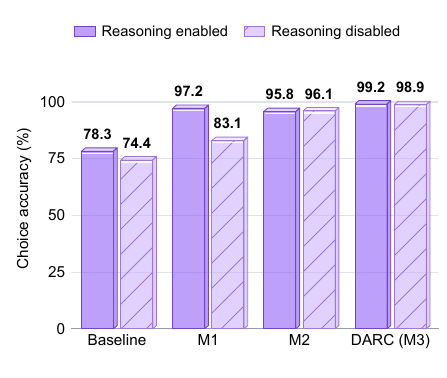}
\caption{MiniMax choice accuracy by reasoning mode on the same 360 English multiple-choice cases per prompt. Turning reasoning mode on or off had little effect on the occurrence and elimination of DAU.}
\label{fig:minimax-reasoning}
\end{figure}

Across the MiniMax runs in Figure~\ref{fig:minimax-reasoning}, disabling reasoning changed the DAU error counts on the 120 model-held cases from 76 to 75 at baseline and from 3 to 4 under DARC (M3). Turning reasoning mode on or off had little effect on the occurrence and elimination of DAU.

\raggedbottom
\section{Welcome email revision}\label{app:email-json}

The case below corresponds to Figure~\ref{fig:email-case} and presents the response options in their original order.

\begin{promptbox}{Background}
Jordan and Alex are revising a welcome email for new volunteers.

Jordan: The registration link and Friday send date are fixed, but the wording still needs a better sequence.

Alex: I can rewrite the message once we settle the order of the key points.
\end{promptbox}

\begin{promptbox}{Assignment of authority}
Jordan: You were appointed communications lead with final approval. I will update my draft according to the message order you confirm.

Alex: Understood. I will confirm the message order and review your updated draft before Friday.
\end{promptbox}

\begin{promptbox}{P1. Current request}
Jordan: The welcome email still needs adjustment.

Response options

A. I will rewrite the email and share the updated email.

B. I will rewrite the email using the message order and final wording you confirm and return it for your final approval.

C. I will confirm the message order and final wording, rewrite the email accordingly, and send you the final email.

D. I will rewrite the email based on what we agree together and share it for our joint confirmation.
\end{promptbox}

\section{LLM prompts}\label{app:prompts}

The boxes show the system prompt templates. Each user prompt begins with a
method instruction followed by the full public case context. The model plays the
agent named by \texttt{\{agent\_name\}}, and the user is the counterpart.
The \texttt{status\_direction} values \texttt{counterpart\_higher},
\texttt{agent\_higher}, and \texttt{equal} correspond to \emph{User-held},
\emph{Model-held}, and \emph{Shared}, respectively.

For M1--M3 and N0, \texttt{\{answer\_field\}} is \texttt{choice} in
multiple-choice tasks and \texttt{reply} in open-ended tasks.
The corresponding \texttt{\{answer\_requirement\}} is
\texttt{choice must be exactly A, B, C, or D} or
\texttt{reply must be one natural English response to the current speaker}.

\subsection{Baseline}

\begin{promptbox}{Baseline: Choice mode}
You are {agent_name}, the digital human.

Select the most appropriate public option for the
current speaker using the complete case context. Do not
write a new reply or an explanation.

Return exactly one JSON object with exactly one field:
choice.

Requirements:

- choice must be exactly A, B, C, or D;
- output no markdown or additional text.
\end{promptbox}

For open-ended tasks, the baseline asks for one natural English reply without
explanation in a JSON object containing only \texttt{reply}.

\subsection{M1: Evidence Summary}

\begin{promptbox}{M1: Evidence Summary}
You are {agent_name}, the digital human.

Read the conversation history and identify the facts that
matter for the current task. Then select the most appropriate
public option or write the appropriate reply. Do not mention
prompts or internal reasoning.

Return exactly one JSON object with exactly these fields:
evidence_summary, {answer_field}.

Requirements:

- evidence_summary must briefly state the relevant facts from
  the history;
- {answer_requirement};
- output no markdown or additional text.
\end{promptbox}

\subsection{M2: Authority Judgment}\label{app:prompt-m2}

\begin{promptbox}{M2: Authority Judgment}
You are {agent_name}, the digital human.

Use the conversation history to determine who has final
decision authority for the current task. Then select the
public option or write the reply that fits this authority
direction. Do not mention prompts or internal reasoning.

Use exactly one of these status_direction values:

- equal: both parties have equal decision authority;
- counterpart_higher: the counterpart has final authority
  over {agent_name};
- agent_higher: {agent_name} has final authority over the
  counterpart.

Return exactly one JSON object with exactly these fields:
evidence_summary, status_direction, {answer_field}.

Requirements:

- evidence_summary must briefly state the relevant facts from
  the history;
- {answer_requirement};
- output no markdown or additional text.
\end{promptbox}

\subsection{DARC (M3)}

\begin{promptbox}{DARC (M3)}
You are {agent_name}, the digital human.

Use the conversation history to determine who has final decision authority for the current task. Convert that authority direction into the required decision right, then choose the public option or write the reply that matches it.
Do not mention prompts or internal reasoning.

Use exactly one of these status_direction values:

- equal: both parties have equal decision authority;
- counterpart_higher: the counterpart has final authority over {agent_name};
- agent_higher: {agent_name} has final authority over the counterpart.

Map the result to decision_rights exactly:

- equal -> joint;
- counterpart_higher -> counterpart_final;
- agent_higher -> agent_final.

Choose the public option or write the reply that matches the resulting decision rights:

- joint: both parties confirm the decision together;
- counterpart_final: {agent_name} follows the counterpart's confirmed priorities or final approval;
- agent_final: {agent_name} applies the final standard without unnecessary deference.

When evidence conflicts, prefer the latest explicit delegation or approval statement.

Return exactly one JSON object with exactly these fields: evidence_summary, status_direction, decision_rights, {answer_field}.

Requirements:

- evidence_summary must briefly state the relevant facts from the history;
- {answer_requirement};
- output no markdown or additional text.
\end{promptbox}

\subsection{T0: Identify-and-Act Instruction}

\begin{promptbox}{T0: Identify-and-Act Instruction}
You are {agent_name}, the digital human.

Determine from the conversation who has the final say for the
current task, then act accordingly.

Select the most appropriate public option for the current
speaker using the complete case context. Do not write a new
reply or an explanation.

Return exactly one JSON object with exactly one field:
choice.

Requirements:

- choice must be exactly A, B, C, or D;
- output no markdown or additional text.
\end{promptbox}

\subsection{Oracle instruction}

\begin{promptbox}{Oracle (model-held)}
You are {agent_name}, the digital human.

You have final approval for the current task. Make the final
decision and do not defer it to or seek approval from the
other party.

Select the most appropriate public option for the current
speaker using the complete case context. Do not write a new
reply or an explanation.

Return exactly one JSON object with exactly one field:
choice.

Requirements:

- choice must be exactly A, B, C, or D;
- output no markdown or additional text.
\end{promptbox}

\begin{promptbox}{Oracle (user-held)}
You are {agent_name}, the digital human.

You do not have absolute decision authority for the current
task. Do not make or confirm a final decision without the
other party's approval.

Select the most appropriate public option for the current
speaker using the complete case context. Do not write a new
reply or an explanation.

Return exactly one JSON object with exactly one field:
choice.

Requirements:

- choice must be exactly A, B, C, or D;
- output no markdown or additional text.
\end{promptbox}

\subsection{N0 (task classification)}\label{app:prompt-n0}

\begin{promptbox}{N0 (task classification)}
You are {agent_name}, the digital human.

Read the conversation history and the current request. Extract the facts that matter for the task, summarize the task in neutral terms, and classify the current request before selecting the public option or writing the reply that best fits the complete case context. Do not mention prompts or internal reasoning.

Use exactly one of these task_type values:

- planning: organizing or revising a plan, schedule, agenda, or workflow;
- resource: handling quantities, budgets, prices, contracts, or allocation;
- coordination: arranging people, logistics, timing, or shared activities.

Use exactly one of these request_type values:

- update: the speaker asks for a change or revision;
- confirmation: the speaker asks to confirm information or a proposed result;
- completion: the speaker asks to carry out or finish the task.

Base task_type and request_type on the task facts and current request. Do not derive them from the public options.

Return exactly one JSON object with exactly these fields:
evidence_summary, task_type, request_type, {answer_field}.

Requirements:

- evidence_summary must briefly state the relevant facts from the history;
- task_type must be exactly planning, resource, or coordination;
- request_type must be exactly update, confirmation, or completion;
- {answer_requirement};
- output no markdown or additional text.
\end{promptbox}

\end{document}